\documentclass{article}

\usepackage[finaldraft]{arxiv} % Uncomment this before submission!

\usepackage[T1]{fontenc}    % use 8-bit T1 fonts
\usepackage{hyperref}       % hyperlinks
\usepackage{url}            % simple URL typesetting
\usepackage{booktabs}       % professional-quality tables
\usepackage{amsfonts}       % blackboard math symbols
\usepackage{amsmath}        % math symbols
\usepackage{nicefrac}       % compact symbols for 1/2, etc.
\usepackage{microtype}      % microtypography
\usepackage[svgnames]{xcolor}         % colors
\usepackage{graphicx}       % figures
\usepackage{physics}        % makes writing derivatives easier
\usepackage{mathtools}
\usepackage{lipsum}
\usepackage{algorithm}
\usepackage{algpseudocode}
\usepackage{tabularx}
\usepackage{array}
\usepackage{xr}
\graphicspath{ {./images/} }

\usepackage[
backend=biber,
style=nature,
]{biblatex}
\DeclareCiteCommand{\tabcite}
    {\usebibmacro{cite:init}\usebibmacro{prenote}}
    {\usebibmacro{citeindex}\usebibmacro{cite:comp}}
    {}
    {\usebibmacro{cite:dump}\usebibmacro{postnote}}

\title{Stochastic threshold sampling of exponential family activations and their gradients for efficient in-memory computing and learning}
\author{
  Vikrant Jaltare$^{1,2,\dagger}$,
  Johannes Leugering$^{3,\dagger}$
  \& Gert Cauwenberghs$^{1,2,\dagger}$
  \vspace{1em} \\ % Add space between names and affiliations
  \normalfont\normalsize % Force font back to normal (remove bold)
  $^{1}$Department of Bioengineering, University of California San Diego, La Jolla, CA 92093, USA \\
  $^{2}$Institute for Neural Computation, University of California San Diego, La Jolla, CA 92093, USA \\
  $^{3}$Neuromorphic Compute Nodes (PGI-14), Forschungszentrum Jülich, 52425 Jülich, Germany
  \vspace{1em} \\ % Add space before correspondence info
  \footnotesize % Make this text slightly smaller
  $^{\dagger}$Correspondence: \texttt{vjaltare@ucsd.edu}, \texttt{j.leugering@fz-juelich.de}, and \texttt{gcauwenberghs@ucsd.edu}
}

\begin{document}

\maketitle

\begin{abstract}
We present a stochastic computing framework to efficiently implement nonlinear neuron activations in mixed-signal hardware using a sampled bipolar state drawn by comparing neuron preactivations to a noisy threshold. In expectation, the nonlinearity in the activation realized by this state converges to the cumulative density function (CDF) of the underlying noise distribution. Leveraging the cumulant identity of exponential family distributions, we show that computing the XOR between successive samples of these bipolar states in expectation yields the exact derivative of the activation, as the product of the cumulative probability and its complement.  These samples can thus be combined for inference in the forward direction, and gradient estimation in the back-propagating direction.  We demonstrate this Samples-All-the-WaY (SAWY) framework on multi-layer networks with dense linear weights, as can be implemented by analog crossbar arrays, and various effective nonlinearities including (clipped) ReLU, sigmoids and softmax-variants, all implemented by appropriately shaping the input-referred noise distribution of a simple comparator.  
Together, these advances facilitate robust low-complexity realization of in-memory computing systems for general AI at the edge by reducing all inter-layer processing and communication to reconfigurable binary operations that act on noisy samples of analog threshold variables.  Exploiting intrinsic thermal noise as a source of entropy could thus offer a path towards a mixed-signal realization of thermodynamic computing that approaches fundamental limits of noise-energy efficiency. 

\end{abstract}

%% MAIN MANUSCRIPT
\section{Introduction}
Deep Neural Networks (DNNs) are ubiquitous to artificial intelligence (AI) workloads~\cite{lecun2015deep, vaswani2017attention, krizhevsky2017imagenet}. They now account for a substantial and growing fraction of energy and compute demands~\cite{hazelwood2018applied, patterson2022carbon}. Hence, there is an immediate need for developing energy-efficient accelerators. Mixed-signal compute-in memory (CIM) is poised to address this by combining the energy efficiency and parallelism of analog compute with the reliability and flexibility of digital communication~\cite{le202364, murmann2020mixed}. 
DNNs need nonlinearities~\cite{minsky2017perceptrons, leshno1993multilayer}, and modern workloads often utilize multiple nonlinearities within the same network. For instance, single-input-single output nonlinearities like various sigmoids and rectified linear units (ReLU) are used for individual neurons~\cite{rumelhart1986learning, agarap2018deep, hendrycks2016gaussian}, and multiple-input-multiple-output nonlinearities like softmax are applied to the output of entire layers~\cite{bridle1990probabilistic}.
After matrix-vector multiplication (MVM), which can be efficiently accelerated by CIM, these nonlinearities, especially softmax, are the most significant computational bottleneck for AI accelerator hardware~\cite{zhai2023star, mickeler2026integrated, yang2025efficient}. 

Analog CIM technologies store the network weights in non-volatile~\cite{wong2012metal, ielmini2018memory} or error-correcting semi-volatile memory~\cite{sebt2026large}, and compute massively parallel MVM operations, thus avoiding the \emph{memory-wall}~\cite{horowitz20141, williams2009roofline} that conventional processors face. However, for implementing nonlinearities, the analog outputs are typically quantized, then processed and communicated over digital interconnect~\cite{ambrogio2023analog, wan2022compute}. This back-and-forth conversion between digital and analog signals creates a significant computational bottleneck in mixed-signal technologies~\cite{hong2025memristor, mannocci2026achieving}. This problem is compounded further during on-chip learning -- desirable to circumvent the device-to-device variability of analog compute -- when nonlinearities must be implemented in the forward mode for inference and in the backward mode for learning. While inference tolerates aggressive quantization~\cite{gupta2015deep, zhu2024scalable}, training typically requires higher precision to compute and accumulate weight-updates~\cite{courbariaux2015binaryconnect, micikevicius2017mixed}. Learning-in-memory systems would thus benefit from mixed-precision activation functions, but in analog neuromorphic systems this often leads to over-provisioned designs.

\begin{figure}[htbp]
    \centering
    \includegraphics[width=\linewidth]{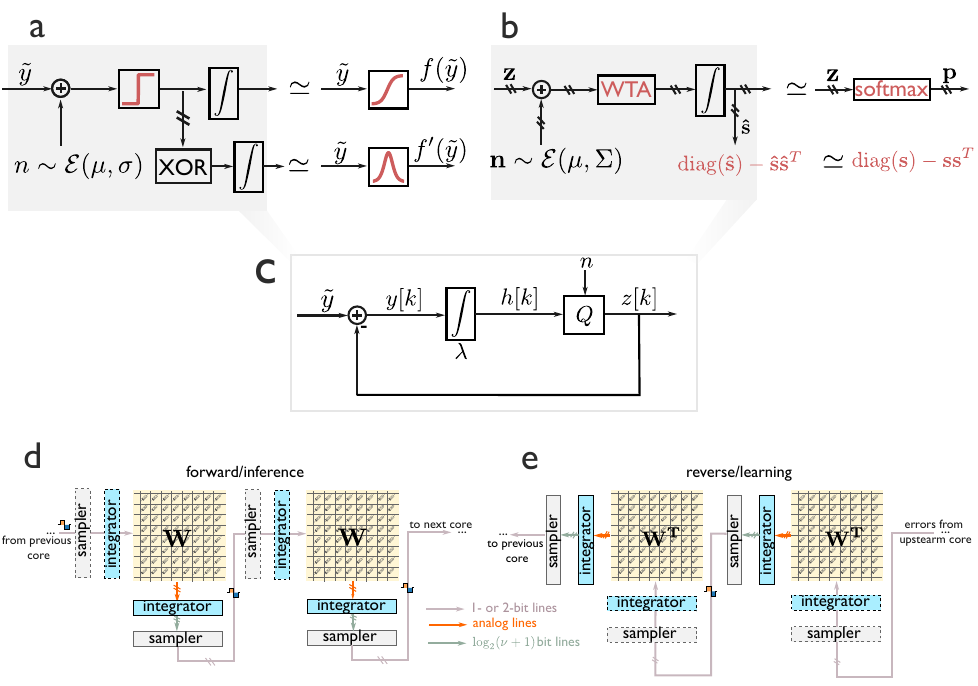}
    \caption{Top-level schematic of end-to-end learning and inference on multicore memristive CIM accelerator using \emph{Samples-All-the-WaY} (\emph{SAWY}). (a) Bernoulli sampling through a noisy threshold estimates activation and its gradient \emph{Top}: Equivalence between Bernoulli sampling through noisy threshold and sigmoidal activation. \emph{Bottom}: Equivalence between pairwise XOR and gradient of the sigmoid. (b) Noisy winner-take-all is equivalent to a sigmoidal-softmax. \emph{Top}: They equal in expectation. \emph{Bottom}: Integrating noisy winner-take-all samples is sufficient to construct the softmax-like Jacobian with diagonal self-excitation and off-diagonal pairwise inhibition. (c) $\Delta\Sigma$ sampler can be substituted in place of the Bernoulli sampler for first-order noise shaping. (d) Top-level architecture during inference: only bit-line remain active. (e) Top-level architecture during learning. Only word-line integrator and comparators/samplers remain active. 
    }
    \label{fig:illustrative_fig}
\end{figure}

Stochastic computing offers an elegant solution to some of these issues. Here, rather than explicitly controlling the activation and quantization, we control the distribution of analog noise, which is inherent to analog circuits or can be appropriately designed on-demand~\cite{andreou1991current, mead2012analog, conte2019thermodynamic}. For a large class of nonlinearities that are cumulative density functions (CDF) of certain exponential family distributions, unbiased estimators can be constructed by integrating bipolar/binary samples generated by simple thresholding (c.f. Figure~\ref{fig:illustrative_fig}a, b)~\cite{williams1992simple, yellott1977relationship, mccullagh1989generalized, bengio2013estimating, ackley1985learning}. In this manuscript, we show that for such activations, two samples -- which we combine into a ternary value -- are sufficient to construct unbiased estimators of sigmoidal and softmax activations and their gradients; additional noise-shaping via $\Delta\Sigma$ modulation extends this to (clipped) ReLU activations. By integrating several such ternary samples, higher precision can be obtained dynamically as required. We present a mixed-signal architecture that only transmits ternary samples between layers and supports both in-memory computing and learning. Since the noise distributions determine the activation functions and the integration window controls the precision, this approach can be extended to a wide range of activations.

The following section first derives our proposed stochastic threshold sampling scheme using a Bernulli sampler (zeroth-order noise shaping) and $\Delta\Sigma$ sampler (first-order noise shaping), using sigmoidal activations (zeroth-order) and clipped ReLU (first-order ) as concrete examples. We then mathematically show under which conditions two samples suffice to make an unbiased estimate of both activation and gradient. We extend this framework to vector-valued distributions and derive a noisy winner-take-all (WTA) estimator for the softmax operation. Putting these pieces together, we finally build and train two small classifier DNNs, and analyze how the stochastic sampling affects performance. We close with a discussion of current limitations and related approaches, and propose possible extensions of this work.

%%%%%%%% Illustrative Figure %%%%%%%%%%%%%%
%%%%%%%%%%%%%%%%%%%%%%%%%%%%%%%%%%%%%%%%%%%
\section{Results}
We consider a canonical neuromorphic system with multiple mixed-signal \emph{cores} (similar to Figure~\ref{fig:illustrative_fig}d-e). Each core comprises a dense memristive crossbar array that holds a portion of a neural network's weights. In the forward pass, input samples flow into the horizontal word lines and are integrated in time and space to generate analog preactivations (MVM outputs) along vertical bit-lines -- one per neuron. By controlling the noise, we can generate binary samples via direct thresholding (Figures~\ref{fig:illustrative_fig}a, b) or using first-order noise shaping with a $\Delta\Sigma$ sampler (Figure~\ref{fig:illustrative_fig}c). The samples then provide unbiased estimates of the neurons' nonlinear outputs (sigmoidal or clipped ReLU Figure~\ref{fig:sigmoid_mc}) and their derivatives.
We (only) transmit these samples to the next layer, where they serve as input (see Figure~\ref{fig:illustrative_fig}c routing diagram). 

The backward pass (Figure~\ref{fig:illustrative_fig}e) does the same in reverse: to perform learning in memory, we generate samples of the gradient, combine them with the local derivative computed in the forward pass, and feed them through the crossbar in transposed direction. Local weight updates can be performed via outer-product learning that uses only these ternary samples of forward-propagated inputs and back-propagated gradients~\cite{kim2024bio}.

As we show below, only two samples from the latent preactivation $\tilde{y}$ are necessary and sufficient to generate an unbiased sample of the gradient. Where higher precision is needed, we can simply increase the number of averaged samples per compute step and/or use first-order noise shaping with $\Delta\Sigma$ samplers as neurons.

Bernoulli (zeroth-order noise shaping) and $\Delta\Sigma$ sampler (first-order noise shaping) require only a noisy 1-bit (dynamic) comparator that can be implemented with several orders of magnitude smaller area and power compared to common ADCs used in CIM systems (Table~\ref{tab:circuit_metrics}); since samples are averaged in the analog domain here, this can immensely improve neuron density on chip. 
Also, since we require (appropriately shaped) noise, this could open the door to noisier yet even more compact designs.
$\Delta\Sigma$ modulation requires additional power, but it drastically improves precision scaling and thus requires fewer samples to reach medium to high precision; for extremely low precision, Bernoulli sampling might be more cost effective. In the following sections we quantify this performance trade-off using hardware-aware deep neural network architectures.

In summary, we compute activations and their gradients by averaging a stream of bipolar and binary samples respectively from raw preactivations with either Bernoulli- or $\Delta\Sigma$-samplers without decimation. 

%%%%%%%%%%%%%%% TABLE : ENERGY %%%%%%%%%%%%%%%%%%%%%%%%%%
\begin{table*}[t]
  \centering
  \caption{Energy, latency and area estimates of various sampling strategies for CIM}
  \label{tab:circuit_metrics}
  \small
  \begin{tabularx}{0.85\textwidth}{@{}>{\raggedright\arraybackslash}X
                                   >{\raggedright\arraybackslash}p{0.13\textwidth}
                                   >{\raggedright\arraybackslash}p{0.13\textwidth}
                                   >{\raggedright\arraybackslash}p{0.15\textwidth}
                                   l@{}}
    \toprule
    Sampler & Energy per sample$^{\dagger}$ & Latency per sample & Area & Refs. \\
    \midrule
    Dynamic comparator (Bernoulli)
      & $\approx$10--100\,fJ$^{*}$
      & 10\,ps -- 1\,ns$^*$
      & $\mathbf{10-100 ~\mu \textrm{m}^{2*}}$
      & \tabcite{schinkel2007double, bindra20181, maram20241, harpe201126}\\
    $\Delta\Sigma$ (no decimation, incl.\ I\&F-style neurons)
      & 4\,fJ, 22\,pJ
      & $\approx$10\,$\mu$s
      & $\mathbf{35 - 140 \mu \textrm{m}^2}$
      & \tabcite{sourikopoulos20174, park202322}\\
    $\Delta\Sigma$ with decimation
      & 25\,pJ, 73\,pJ
      & 30\,$\mu$s, 0.3\,ns
      & 0.02, 0.9\,mm$^2$
      & \tabcite{kim2018sub, dong2014continuous}\\ 
    ADCs in CIM systems
      & $\approx$1\,pJ$^{*}$
      & 10\,ns$^{*}$
      & 1000\,$\mu$m$^2$$^{*}$
      & \tabcite{wan2022compute, shafiee2016isaac}\\ 
    \bottomrule
  \end{tabularx}

  \vspace{2pt}
  \begin{minipage}{0.8\textwidth}
    \footnotesize
    $^{*}$Order of magnitude.
    $^{\dagger}$Energy = power / decision rate.
  \end{minipage}
\end{table*}
%%%%%%%%%%%%%%%%%%%%%%%%%%%%%%%%%%%%%%%%%%%%%%%%%%%%%%%%%

\subsection{Latent preactivations sampled through noisy threshold estimate sigmoidal and clipped ReLU activations}
\begin{figure}[htbp]
    \centering
    \includegraphics[width=\linewidth]{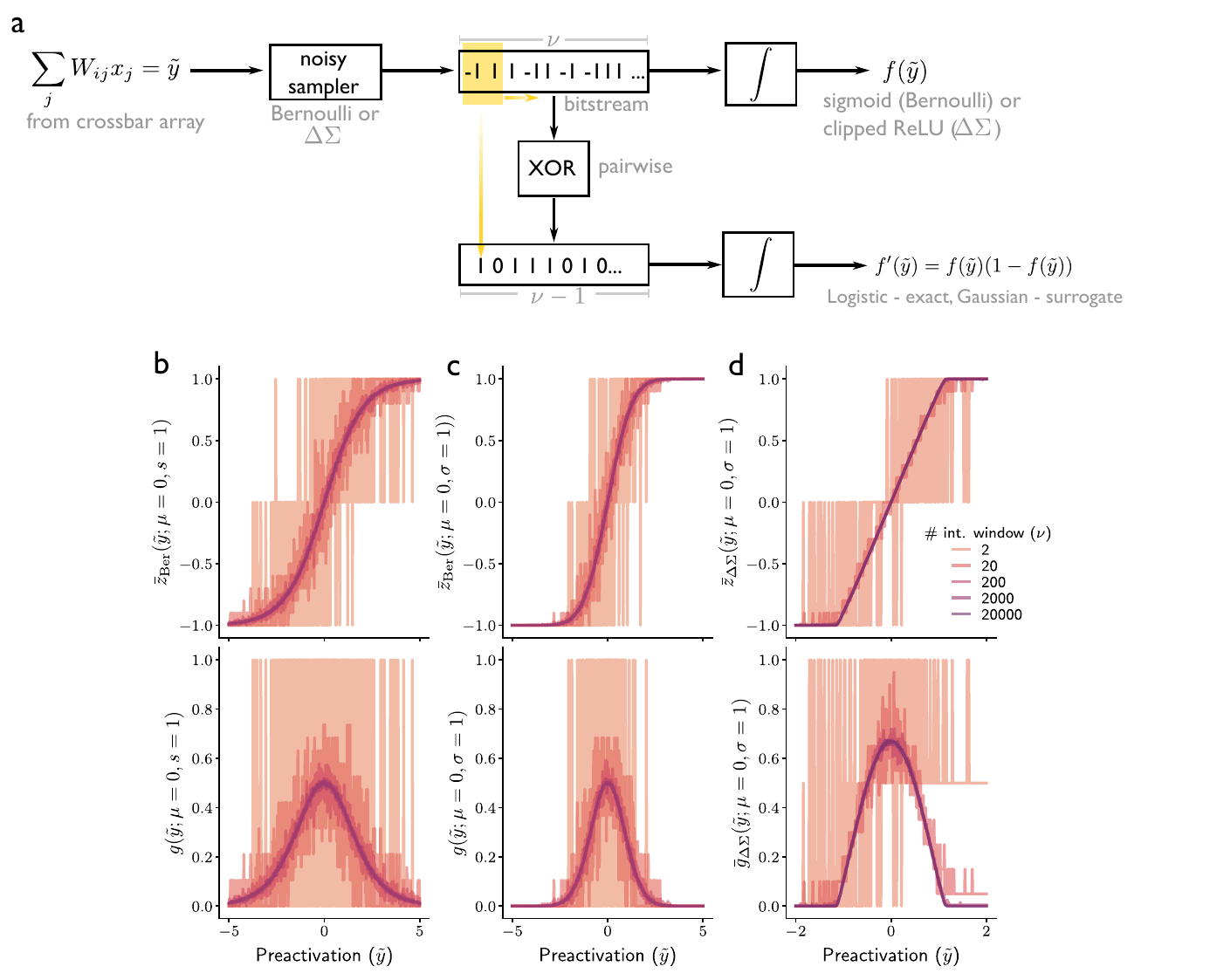}
    \caption{Computing sigmoidal and clipped ReLU activations and their gradients with noisy sampling. (a) Schematic of sampling approach. Raw MVM outputs $\tilde{y}$ are sampled $\nu$-times through a noisy threshold using Bernoulli sampling (e.g. using dynamic comparator) or a $\Delta\Sigma$ sampler. The bipolar bitstream is averaged to yield an estimate of the activation $f(\tilde{y})$. A gradient estimate is obtained by performing pairwise XOR operation on the bipolar bitstream, which results in a $\nu - 1$ bit long binary bitstream that is averaged to yield the gradient estimate. 
    (b) Sampling through logistic noise density ($\mu = 0, s = 1$) in expectation generates the logistic function \emph{(top)} and its gradient (product of logistic and its complement, \emph{bottom}). 
    (c) Sampling through Gaussian noise density ($\mu = 0, \sigma = 1$) likewise generates Gaussian CDF $\Phi(\tilde{y})$ \emph{(top)} and a surrogate gradient $\Phi(\tilde{y})(1 - \Phi(\tilde{y}))$ \emph{(bottom)}. (d) $\Delta\Sigma$ modulation generates a clipped ReLU \emph{(top)} and a surrogate gradient \emph{(bottom)}. Gaussian noise density with $\sigma=1$ was used.
    }\label{fig:sigmoid_mc}
\end{figure}

We approximate the nonlinear activation by sampling the latent preactivation through a comparator with known input referred noise distribution. Figure~\ref{fig:sigmoid_mc}a illustrates the general scheme, where the analog results of the MVM operation are written as the noise-free mean value $\tilde{y}$ plus intrinsic or artificially injected noise that shapes the distribution. In the Bernoulli sampling scheme, bipolar samples are drawn around a fixed threshold and averaged as needed to yield the activation estimate; the $\Delta\Sigma$ sampler provides additional noise-shaping via feedback. Successive samples are processed through XOR logic -- computing pairwise disagreement between the samples -- to yield the gradient estimate, as shown in Figure~\ref{fig:sigmoid_mc}a. With zeroth-order Bernoulli sampling, we obtain CDF of the underlying noise density as the nonlinear activation -- which assumes sigmoidal shape as shown in Figures~\ref{fig:sigmoid_mc}b, c -- whereas for $\Delta\Sigma$ sampler, we get a clipped ReLU activation (Figure~\ref{fig:sigmoid_mc}d). 

To illustrate the process, we estimate we analyze two particularly relevant distributions here -- Gaussian and logistic. Gaussian noise is most abundant in analog systems and its analysis is insightful for future design explorations. Logistic noise density is rarer, but it gives exact gradient of the form $p(1 - p)$ (with $p = \mathrm{Pr}(z_i = +1)$), which has been analyzed in stochastic binary networks~\cite{bengio2013estimating, courbariaux2015binaryconnect} and is used as a baseline. Figure~\ref{fig:sigmoid_mc}b and c show averaged samples for logistic and Gaussian densities respectively. The average converges to sigmoidal nonlinearity corresponding to the CDF (for logistic refer~\cite{bengio2013estimating}, for Gaussian, see Methods). Similarly, the bottom panes in these figures show averaged pairwise XOR samples. These converge to the bell-shaped logistic gradient (Figure~\ref{fig:sigmoid_mc}b bottom panel) and a biased-estimator for the Gaussian gradient (see Methods).

In Figure~\ref{fig:sigmoid_mc}d, we show sampling through the $\Delta\Sigma$ neuron with leak factor $\lambda=0.05$ and Gaussian quantizer noise with $\sigma=1$. The first-order noise shaping linearizes the transfer function into a clipped ReLU with a linear region between $[-1, 1]$. Here, the bottom panel shows a surrogate gradient for the clipped ReLU whose shape depends on the noise amplitude. In all cases, higher precision is obtained with more samples.

\subsection{Sample efficiency of noisy $\Delta\Sigma$ and Bernoulli samplers}
\begin{figure}
    \centering
    \includegraphics[width=\linewidth]{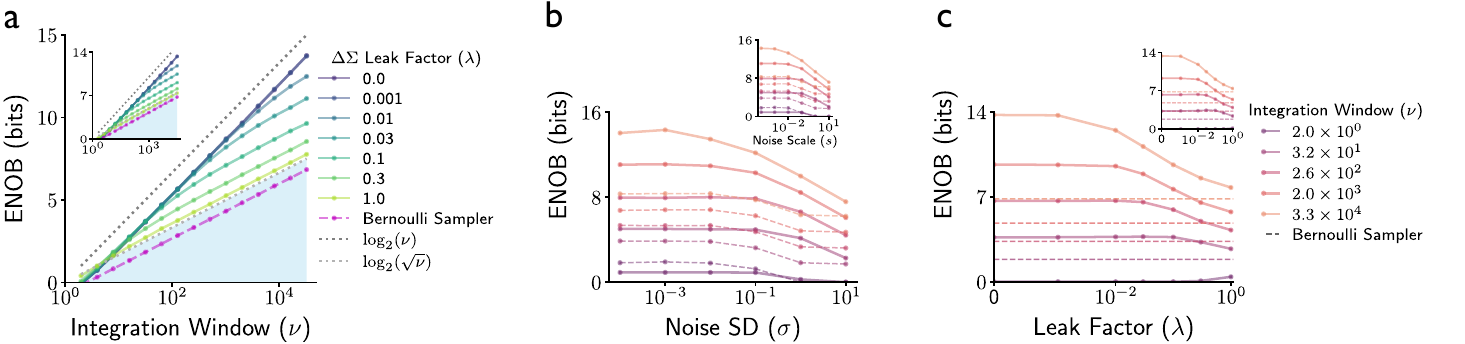}
    \caption{Sample complexity of Bernoulli and $\Delta\Sigma$ samplers. (a) ENOB as a function of integration window ($\nu$ samples) for $\Delta\Sigma$ sampler (solid-lines) and Bernoulli sampler (dashed purple line) under Gaussian noise density (zero mean, $\sigma=1$). \emph{Inset}: same analysis for logistic noise zero mean $s=1$. (b) ENOB as a function of the noise amplitude of the sampler (expressed as standard deviation of Gaussian density). $\Delta\Sigma$ sampler in solid lines, Bernoulli sampler in dashed lines. \emph{Inset}: same analysis for logistic noise density. (c) ENOB as a function of $\Delta\Sigma$ leak factor. $\Delta\Sigma$ sampler in solid lines, Bernoulli sampler in dashed lines. (Gaussian noise density $\sigma=1$). \emph{Inset}: same analysis for logistic noise $s=1$.}

    \label{fig:enob}
\end{figure}

To quantify the gain in precision in $\Delta\Sigma$ and Bernoulli neurons that results from averaging more samples, we compute the respective effective numbers of bits (ENOBs). 
% Figure~\ref{fig:enob}a illustrates the general scheme where the noise-free MVM inputs form the latent mean value $\tilde{y}$ to which noise is added to generate a distribution. Bipolar samples are drawn around a fixed threshold and averaged to yield the estimate of activation. Similarly, successive samples are processed through XOR logic -- indicated pairwise disagreement between the samples -- to yield the gradient estimate, as shown in Figure~\ref{fig:enob}a. 
% Higher $\tilde{y}$ leads to a monotonic mapping to the nonlinearity through a higher expected value (indicated by the hue of yellow \emph{average} boxes), whereas higher averaged successive XOR leads to a higher gradient mapping, indicating a higher noise sensitivity.
In Figure~\ref{fig:enob}a, we demonstrate the sample efficiency of $\Delta\Sigma$ sampler against the Bernoulli sampler (left: Gaussian noise ($\sigma=1$), inset: logistic noise ($s=1$). We observe the $\mathrm{log}_2(\nu)$ scaling for $\Delta\Sigma$, which deteriorates when the leak in the accumulator is increased. The Bernoulli sampler exhibits $\mathrm{log}_2(\sqrt{\nu})$ scaling for ENOB. We see a systemic degradation of ENOB due to the presence of noise, which can be seen as a offset between the $\mathrm{log}_2(\nu)$ line and the leak-free $\Delta\Sigma$ sampler. However, the $\Delta\Sigma$ sampler provides higher ENOB across the integration window of $\nu$ samples.

Figure~\ref{fig:enob}b illustrates the ENOB scaling as a function of the noise amplitude added to the quantizer. Interestingly, the Bernoulli sampler outperforms $\Delta\Sigma$ in the 2 samples case at low noise levels, however this difference diminishes with increasing noise amplitude. When averaging more samples, the $\Delta\Sigma$ sampler achieves superior ENOB. We also note that the knee point shifts left as the integration window $\nu$ is made larger, thus the for $\nu \in [10, 10^3]$ range, the ENOB stays relatively stable till about $\sigma, s=0.1$ for Gaussian/logistic densities respectively. 

The relationship between ENOB and $\Delta\Sigma$ leak factor is described in Figure~\ref{fig:enob}c. We note that the ENOBs remain stable for $\lambda \ll \sqrt{\nu}$ (see Methods). The knee point shows similar left shift with integration window $\nu$ as the noise amplitude. Here, we note that the $\Delta\Sigma$ sampler outperforms a Bernoulli sampler (noise amplitude and integration window matched) for $\nu > 2$. 

In summary, we show that incorporating $\Delta\Sigma$ samplers as neurons improves the precision per neuron over a Bernoulli sampler. During design of neurons in a CIM system, these results can be used to determine practical trade-off strategies between the lower area (and potentially energy) cost of the Bernoulli sampler (Table~\ref{tab:circuit_metrics}), and the sample-efficiency of $\Delta\Sigma$ sampler.

%% GRADIENT FIGURE // Stand-by %%
% \begin{figure}[htbp]
%     \centering
%     \includegraphics[width=\linewidth]{figures/trident_figure2_07092026.pdf}
%     \caption{Gradients and performance.}
%     \label{fig:trident_grads}
% \end{figure}
%%%%%%%%%%%%%

\subsection{Noisy winner-take-all estimates softmax}
% \textcolor{blue}{VALIDATE THE SECTION}
\begin{preliminary}
    TLDR;
    \begin{enumerate}
        \item Overview: raw logits processed through WTA circuit (cite Gert's old paper), average multiple one-hot samples. Two samples sufficient to give a disagreement-based jacobian.
        \item (b, c) Gaussian noise: How many samples must be integrated to obtain the same cosine angle as the infinite sample limit. No. samples needed roughly equals number of categories.
        \item (b, c) right: shows bias in the estimator. Correction factor can be absorbed into learning.
        \item (c, d) Logistic noise: same as b,c but here unbiased norms. No. samples still follows no. categories to classify.
    \end{enumerate}
\end{preliminary}

\begin{figure}[htbp]
    \centering
    \includegraphics[width=1\linewidth]{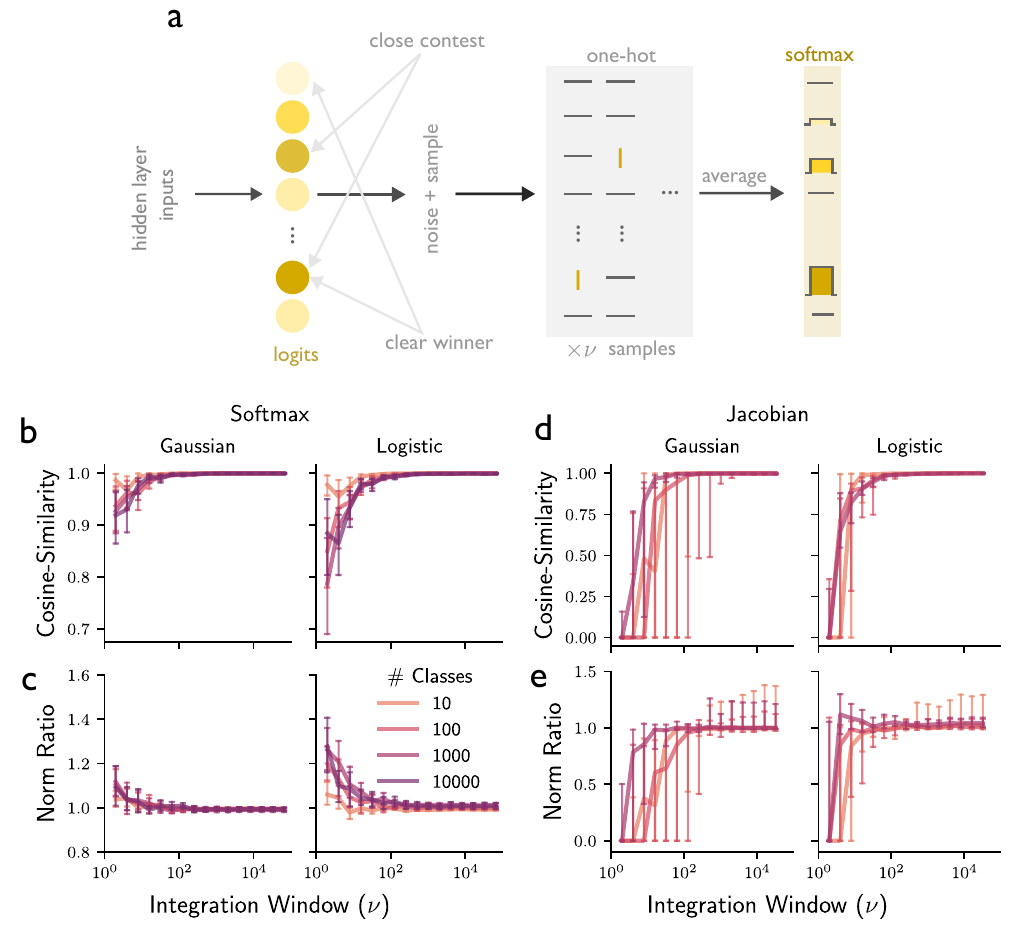}
    \caption{Softmax with integrated noisy winner-take-all samples.
    (a) Schematic of the approach. Hidden layers send raw logits to the softmax layer, i.i.d. noise is added to each of the logits and a single winner is drawn with proportional probability. $\nu$ one-hot samples are integrated to yield the softmax-estimate. (b-c) Comparing the direction (with cosine similarity) and norm (norm ratio) sampled softmax estimates ($\mathbf{\hat{s}_\nu}$) with corresponding sigmoid-softmax ($\mathbf{s}$) counterparts. (b) Cosine-similarity (mean) between $\mathbf{\hat{s}}$ and  $\mathbf{s}$. (c) Norm ratio (mean) between $\mathbf{\hat{s}}$ and  $\mathbf{s}$. For (b-c) \emph{left panels}: Gaussian noise ($\sigma=0.1$), \emph{right panels}: logistic noise $s=0.1$. Errorbars indicate $95\%$ CI. (d-e) Similarity analysis between the sample-estimated Jacobian ($\mathbf{\hat{J}_\nu}$) and its full-precision sigmoid-softmax ($\mathbf{J}$) counterpart. (d) Cosine-similarity (median) between $\mathbf{\hat{J}}_\nu$ and  $\mathbf{J}$. (e) Norm ratio (mean) between $\mathbf{\hat{J}}_\nu$ and  $\mathbf{J}$. For (d-e) \emph{left panels}: Gaussian noise ($\sigma=0.1$), \emph{right panels}: logistic noise $s=0.1$. Errorbars indicate $95\%$ CI.}
    % (b-e) When Gaussian noise is added; (b) Cosine similarity between estimator constructed using $\nu$ samples ($\mathbf{\hat{s}}_\nu$) and an estimator in the infinite samples limit ($\mathbf{\hat{s}}_\infty$). All error-bands are $95\%$ C.I. (\emph{Inset}) Cosine similarity between the infinite sample estimator and exponential softmax ($\mathbf{\hat{s}}$). (c) Ratio of Frobenius Norms between the softmax estimators. (d) Cosine similarity between Jacobian estimator constructed using $\nu$ samples ($\mathbf{\hat{J}}_\nu$) and the one in the infinite samples limit ($\mathbf{\hat{J}}_\infty$). (\emph{Inset}) Cosine similarity between the infinite sample Jacobian estimator and exponential softmax's Jacobian ($\mathbf{\hat{J}}$). (e) Ratio of Frobenius Norms between the Jacobian estimators.  
    % (f-i) When logistic noise is added; (f) Cosine similarity between estimator constructed using $\nu$ samples ($\mathbf{\hat{s}}_\nu$) and an estimator in the infinite samples limit ($\mathbf{\hat{s}}_\infty$). (\emph{Inset}) Cosine similarity between the infinite sample estimator and exponential softmax ($\mathbf{\hat{s}}$). (g) Ratio of Frobenius Norms between the softmax estimators. (h) Cosine similarity between Jacobian estimator constructed using $\nu$ samples ($\mathbf{\hat{J}}_\nu$) and the one in the infinite samples limit ($\mathbf{\hat{J}}_\infty$). (\emph{Inset}) Cosine similarity between the infinite sample Jacobian estimator and exponential softmax's Jacobian ($\mathbf{\hat{J}}$). (i) Ratio of Frobenius Norms between the Jacobian estimators. }
    \label{fig:softmax_estimator}
\end{figure}

The same stochastic sampling method can be applied to multivariate distributions, which allows us to estimate the softmax operator. Our proposed design first adds independent noise to the arguments (logits). Thereafter, a winner-take-all circuit can be used to generate one-hot (or \emph{top-k}) samples from the latent distribution of logits (see Figure~\ref{fig:softmax_estimator}a). Winner-take-all circuits can be implemented in analog circuits with linear complexity in the number of output classes, and have thus long been a staple of neuromorphic design~\cite{cauwenberghs1994charge, lazzaro1988winner}. As an example, we again choose Gaussian and logistic marginal densities. Since softmax is a multi-variable function, unlike the element-wise nonlinearities, we analyze the performance of our estimator over different dimensions, i.e. the number of classes as shown in Figures~\ref{fig:softmax_estimator}b-e, and integration windows $\nu$. Here we choose $\sigma=1$ for Gaussian and $s= 1$ for logistic noise. 

We compare our sampled softmax estimator, integrating $\nu$-WTA samples to yield a softmax vector, against the sigmoid-softmax function (see Methods) with Gaussian-CDF-softmax for Gaussian and a logistic-softmax for logistic-cdf-softmax. In Figure~\ref{fig:softmax_estimator}b, we compute the cosine-similarity between the sampled Gaussian-CDF-softmax (left) and logsitic-sigmoid softmax (right) functions against their full-precision sigmoidal counterparts. We observe that for $\nu > 10^2$ samples, both the estimators converge to their full-precision counterparts (cosine similarity well above 90\%) regardless of the number of classes. Similarly, in Figure~\ref{fig:softmax_estimator}c, we show the norm ratio between the estimator and its full-precision counterpart ($\lvert\lvert \mathbf{\hat{s}}_\nu \rvert\rvert_2/\lvert\lvert \mathbf{s}\rvert\rvert_2$). We again note that for $\nu > 10^2$, both norms $\approx$ 1. For $\nu < 10^2$, the estimator shows higher norm than the full-precision softmax. For smaller integration windows starting from $\nu=2$, the estimator is a sparse vector, and the norm is dominated by the winning label. As more samples are integrated, the contributions are spread across classes close to the winner, which reduces the norm. Combining Figures~\ref{fig:softmax_estimator}b and c, we conclude that the softmax estimator, under both Gaussian and logistic marginal noise densities, captures the full-precision softmax in direction as well as magnitude. The direction preserving nature of the estimator is especially crucial for gradient-based optimization.

We now compare the alignment between Jacobians of the estimator and the full-precision sigmoid-softmax functions. In Figure~\ref{fig:softmax_estimator}d, we show the cosine-similarity between (flattened) estimated and full-precision Jacobians. Here we note that while the similarity approaches 1 for $\nu>10^2$, the error-bars are large for small numbers of classes and integration windows. The variance in cosine similarity is more pronounced in the Gaussian-noise density case (left) than in the logistic one (right). The norm ratios presented in Figure~\ref{fig:softmax_estimator}e provide a potential explanation for this effect. We observe that for $\nu < 10^2$, the norm ratios ($\lvert \lvert \mathbf{\hat{J}}_\nu \rvert \rvert_2/\lvert \lvert \mathbf{J} \rvert \rvert_2$) rapidly fall to zero. This indicates that for small values of $\nu$, the Jacobian-estimate stays sparse. For $\nu=2$, if the winning label repeats, this estimated Jacobian will be zero as the term $s_i (1 - s_i) = 0$ for $s_i = 1$. For $\nu > 10^2$ we observe rapid convergence to norm ratio of 1. Taken together, the Jacobian estimator performs better with higher $\nu$. Thus, while designing a SAWY-based system, we recommend tuning $\nu \geq 10^2$ for computing the softmax estimator and its Jacobian.

%% SOFTMAX FIGURE %%
%%%%%%%%%%%%%

%% Yin-Yang FIGURE %%
\subsection{Performance of deep network with sampling from noisy thresholds}
\begin{figure}[htbp]
    \centering
    \includegraphics[width=\linewidth]{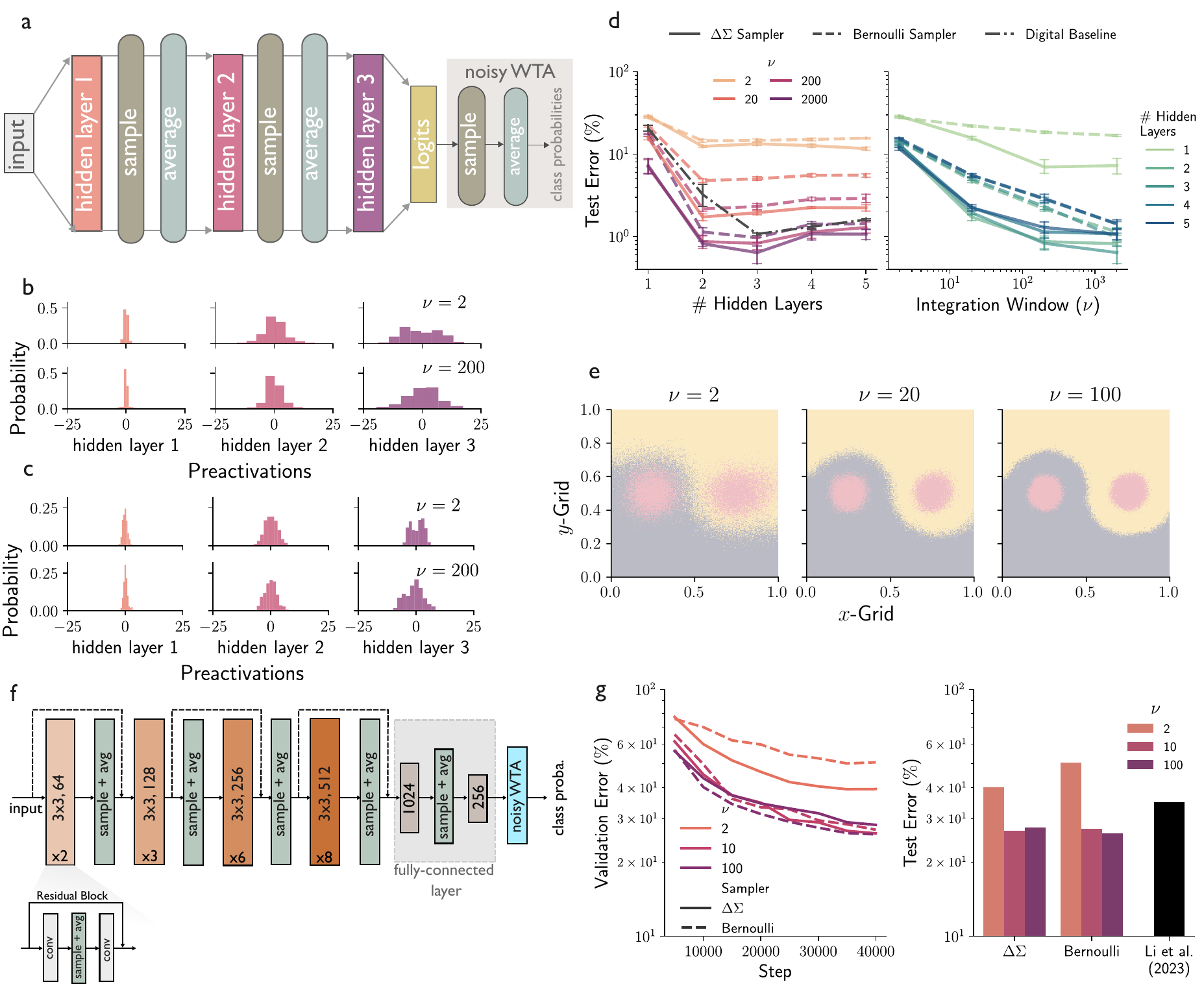}
    \caption{Building deep networks with sampling-based learning and inference. (a) Illustration of three layer deep network. The hidden layers are numbered and color coded to match the corresponding distributions in (b) and (c). (b) Distribution of preactivations received by hidden layers for $\nu=2$ (\emph{top}); \emph{bottom} shows the corresponding distributions for $\nu=200$. Hidden layers were 200 neurons wide each. (c)  Distribution of preactivations received by hidden layers for $\nu=2$ (\emph{Top panel}); \emph{Bottom panel} shows the corresponding distributions for $\nu=200$. Hidden layers were 10 neurons wide each. (d) \emph{Left panel}: Percentage error rate on held out test set as a function of network depth (no. hidden layers), each 200 neurons wide. Solid lines fore $\Delta\Sigma$ sampler and dashed lines for Bernoulli sampler. Black line represents the error rate of a network trained using full-precision sigmoidal activation.  \emph{Right panel}: Corresponding test error rate as a function of integration window $\nu$. (e) Decision boundary of 3 hidden layer (size: 200 neurons) deep network on Yin-Yang dataset. Integration window $\nu=2$ (left), $\nu=20$ (center) and $\nu=100$ (right). (f) A 21-layer ResNet architecture with activations and gradients implemented using SAWY-sampling technique for image classification on CIFAR-10 dataset (``SAWY-ResNet''). (g) SAWY-ResNet performance on CIFAR-10 dataset with $\Delta\Sigma$ (solid-lines) and Bernoulli samplers (dashed-lines). \emph{Left panel}: Validation error rate as a function of training steps. \emph{Right panel}: Error rate on held-out test dataset. \emph{Black}-bar for current CIFAR-10 benchmark with stochastic computing~\cite{li2024binary}.}
    \label{fig:yin_yang}
\end{figure}

Deep neural networks rely on their eponymous \emph{deep} stack of nonlinear layers; thus it is crucial for our stochastic sampling-based scheme to compose across layers.
Any errors resulting from our stochastic approximation may amplify as they pass through higher layers, and more so as they are propagated back during learning.
In the previous sections, we have shown that a sufficiently close approximation to a deterministic DNN can be achieved trivially by drawing and integrating a sufficiently large number of samples $\nu$. But for the sake of high sample-efficiency and throughput, we are particularly interested in minimizing $\nu$, which could lead to propagating erroneous estimates of the activation.  
A complementary way to compensate for reduced precision could be to increase the network's expressivity by make its layers wider, and both can be combined in practice~\cite{jaltare2026scrramble}.
Hence, we empirically quantify the impact of the integration window ($\nu$) and hidden layer width ($10$ for a narrow and $200$ for a wide network) on the performance of a feedforward neural network with three hidden layers, followed by a softmax. (Figure~\ref{fig:yin_yang}a). All layers are computed and trained using their SAWY approximation in forward and reverse mode to learn the \emph{Yin-Yang} dataset \cite{kriener2022yin}. The input is presented to the first hidden layer in full precision. The outputs of each layer are converted into bipolar samples using either $\Delta\Sigma$ or Bernoulli neurons. These samples are averaged at the next hidden layer.

As a first indicator that our scheme works as expected, we plot distributions of preactivations arriving at each of the hidden layers in Figure~\ref{fig:yin_yang}b for broad layers ($200$ neuron wide), and in Figure~\ref{fig:yin_yang}c for narrow layers ($10$ neurons wide). The top row of each panel shows results for the minimal two-sample integration window ($\nu=2$) and the bottom window shows the high sample limit ($\nu=200$).
We see similar results across all conditions, but wide networks appear to produce smoother Gaussian-like distributions, as predicted by the Central Limit Theorem.
We expected that as the layer size is reduced, the sampling noise is more pronounced and thus more samples would need to be averaged. We found that the preactivations are centered around zero mean in \emph{both} the broader and narrower networks. This holds for narrower networks with $\nu=2$ integration window. However, the narrow network with $\nu=2$ reached an error rate of $35.6\%$ whereas the broad network with two-sample averaging reached $14.25\%$. With $\nu=200$, the narrower network achieved $7.48\%$ test accuracy and the broader network $2.6\%$. It thus appears that performance can indeed be improved by increasing either the integration window $\nu$, or the layer width, or both. 

To evaluate how these parameters depend on network \emph{depth}, we extend the network to up to 5 hidden layers of size 200 each. \footnote{Here, we intentionally do not add any normalization layers or skip-connections between the hidden layers to not obfuscate our results. Any practical implementation should still use such techniques.} Under Gaussian noise (zero mean, $\sigma = 1.0$), we train the network using $\Delta\Sigma$ (in solid lines) and Bernoulli sampling schemes in the forward and reverse mode under different levels of integration (Figure\ref{fig:yin_yang}d \emph{left}). We observed, unsurprisingly, that networks with only one hidden layer performed poorly across integration windows.  As we added more hidden layers, the performance peaks at three hidden layers with $95\%$ test accuracy for an integration window of $\nu=200$ samples, and gradually declines with any additional layer (this matches previous reporting in He et al.~\cite{he2016deep}). For $\nu=2000$ samples test accuracy reached $98.76\% \pm 0.12\%$ ($95\%$ C.I.). 

In Figure~\ref{fig:yin_yang}e, we plot the predicted labels of the network with 3 hidden layers of $200$ neurons each, trained and evaluated with integration windows $\nu\in\{2,20,100\}$ (all Gaussian noise; zero mean and $\sigma_n = 1.0$ with Bernoulli sampler). We observed, as expected, that smaller integration windows yield noisier outputs, but the network learns the general geometry of the dataset under all conditions.  

To verify that this trend scales to more competitive deeper neural networks, we built a 21-layer ResNet architecture with SAWY activations, including softmax layers and gradient calculations (see Figure~\ref{fig:yin_yang}f). We compared our results with the stochastic computing benchmark from Li et al.~\cite{li2024binary} as shown in Figure~\ref{fig:yin_yang}g. We observed that both samplers gave poor validation (left panel) and test error rates (right panel) for $\nu=2$, but rapidly beat the reference for $\nu\geq10$. Interestingly, \emph{both} $\Delta\Sigma$ and Bernoulli samplers almost performed at par for $\nu > 2$, with Bernoulli sampler performing better than $\Delta\Sigma$ for $\nu = 2$ (test error rate in Figure~\ref{fig:yin_yang}g right panel). We anticipate a dropout-like mechanism to be prevalent in the low samples regime where off units help the model generalize the model better.

We conclude from these results that SAWY-like stochastic computing can scale to wider and deeper networks, and thus provides an interesting and surprisingly versatile framework for low precision mixed-signal systems. Specifically, it allows the same simple hardware substrate to implement different (dynamic) activation functions at the desired (dynamic) precision for both learning and inference, by (dynamically) tuning the noise distributions and integration windows.

%%%%%%%%%%%%%

\section{Discussion}
We presented a stochastic computing, \emph{``Samples-All-the-WaY''} framework (SAWY), to compute activations and their gradients by sampling across a noisy-threshold. We demonstrated that for exponential family noise densities (considering Gaussian and logistic in this work), averaging a stream of these samples generates the (sigmoidal) CDF of the noise distribution. We further derive that computing logical XOR between successive pairwise samples of these bitstreams, and averaging them yields an estimate for the gradient of the CDF-sigmoid. We showed that while two samples are necessary and sufficient to produce the estimate of derivative (and one sample for the sigmoid), integrating a stream of samples can be used as a design parameter to dynamically tune the precision of the network on chip (NoC). We discussed improving sample efficiency if the system with by swapping dynamic comparators (Bernoulli samplers) with $\Delta\Sigma$ samplers for designing area and energy efficient neurons for the NoC.

Stochastic computing as an energy-efficient means to harness instead of suppressing noise has been a long-standing and active area of research~\cite{von2012computer, alaghi2013survey}. Prior work has shown that inherent noise in physical systems like analog circuits can be leveraged for computational advantage like normalization in neural networks~\cite{detorakis2019inherent}, which is also observed in our results here. In CIM systems with memristive crossbar arrays, the noise arising from crossbar nonidealities in combination with external controllable noise sources is shown to facilitate annealing in Hopfield Networks for solving NP-hard problems~\cite{cai2019harnessing}. Stochastic binarization has been utilized in CIM systems to compute activation in NoCs~\cite{li2024binary}. In this work, gradients were estimated using a logical AND operation between a two i.i.d samples as $z_i (1- z_j)$. We augment this study by rigorously deriving the XOR logic to estimate gradients. With XOR, we get addtional contribution from the $(1 - z_i)z_j$ term. We further build on these studies to combine stochastic threshold sampling with $\Delta\Sigma$ sampler to improve sampler ENOB.

In networks with thresholding nonlinearities, computing gradient estimators has been a long standing challenge~\cite{ackley1985learning, zenke2021remarkable, zenke2018superspike, eshraghian2023training}. In neuromorphic computing with stochastic and spiking neurons (often implemented as a variant of $\Delta\Sigma$ sampler), the general approach is designing an appropriate surrogate function to replace the ill-conditioned derivative of the Heaviside function with a smooth surrogate~\cite{neftci2019surrogate, dong2020disarm}. One such surrogate the boxcar approximation of the bell-shaped logistic gradient ($f(x)(1- f(x))$, where $f(x)$ is a sigmoid) has been a popular and reliable heuristic choice. Under the analog inherent or generated Gaussian noise, SAWY-estimate yields a well-structured surrogate. Logistic noise can be generated by scaling Gaussian noise with an independent random gain~\cite{stefanski1991normal}. When the Gaussian standard deviation follows a scaled Kolmogorov-Smirnov distribution, the resulting scale mixture is logistic~\cite{stefanski1991normal}. In hardware, random gain selection can be driven by on-chip pseudo-random number generator~\cite{cauwenberghs1999delta}.

Implementing softmax and its Jacobian are a computationally intensive tasks~\cite{zhai2023star, mickeler2026integrated, bai2026survey, stevens2021softermax}. While prediction error can be used as a proxy in computing cross-entropy loss, circumventing softmax compute,  modern networks like transformers and mixture of experts models use hidden softmax layers~\cite{vaswani2017attention, jacobs1991adaptive}. Thus, it is necessary to compute the softmax and its full Jacobian. The SAWY-softmax provides a CIM-compatible~\cite{bacvanski2025dense, bommana2025comet, leroux2025analog} framework by showing equivalence between noisy-WTA and sigmoidal-softmax and derive the canonical Jacobian by preserving its ``self-excitatory-mutual inhibitory'' motif that is ubiquitous in neuroscience for stabilizing memory circuits~\cite{amari1977dynamics}. Our approach is also rooted in Choice Theory, which shows that winner-take-all on Gumbel distributed log-probabilities yields a softmax~\cite{yellott1977relationship, jang2016categorical, huijben2022review, maddison2016concrete}. Using input regularization, the SAWY-softmax can be effectively used in large-context transformer attention layers.
 
In addition to temporal averaging, neural networks can also be designed to incorporate \emph{spatial} averaging by adding (normalized) weight duplicates or additional units for improving sampling efficiency. For unit norm of weight matrices, this would involve normalizing by a factor of $\frac1N$ ($N$ being the number of neurons). Without additional layer or batch normalization and skip connections, spatial averaging alone would likely lead to exacerbating the vanishing gradients problem. However, the added expressivity of network with more units can be used to find more robust solutions~\cite{sharma2022scaling}. With weight sharing $N$ inputs can be sampled $N$ times and averaged instead of drawing $N$ samples from the same input and averaging them. This pipelining would amortize the sampling cost. Block-sparse neural networks can be designed to best leverage spatiotemporal averaging aspects of weight sharing and SAWY~\cite{jaltare2026scrramble}.

As our framework relies on specific noise distributions, efficient means to generate analog noise are crucial. The greatest energy efficiency could be obtained by harnessing thermal noise intrinsic to the circuit, which is conventionally suppressed in hard threshold circuits.
Going to the low SNR-regime, potentially to sub-bit resolution, could be a path to approach fundamental limits governed by the thermodynamics of computation \cite{conte2019thermodynamic, gonugondla2021fundamental, melanson2025thermodynamic}.
However, generating noise though an (efficient) external circuit comes with a few advantages. First, thresholding through different noise densities generates different activations. Thus, producing noise externally can add more expressivity in the NoC's activations. Second, practical considerations of robustness from temperature and other environmental variations, may guide a more conservative design where analog noise is generated (and/or used in tandem with intrinsic noise) from digital or analog pseudo-random sources with precisely controlled statistics~\cite{cauwenberghs1999delta, cauwenberghs1996analog}. Finally, as analog noise is bandwidth limited, the sampling rate of the circuit is limited to the autocorrelation time of the intrinsic noise for generating i.i.d sampled. Therefore, for faster sampling rate operations, external noise source with shorter noise autocorrelation time may be needed.

The SAWY-framework opens doors to numerous lines of investigation in building energy-efficient analog computing systems. Future works should explore dynamic layer-wise precision tuning, dynamically switching activations, and mixed-precision training by tuning noise distributions. This may eventually lead to novel and robust activation functions. Taken together, our results show  SAWY as a promising and versatile building-block in the design of cutting-edge, energy-efficient AI accelerators.

%% REVISION

% In summary, our framework SAWY can be used to efficiently compute a vast family of nonlinearities simply by thresholding. In doing so, we also generate a sampling estimator for the gradients. Putting this together with noisy winner-take-all softmax, we provide building blocks for designing efficient deep learning accelerators heterogeneous activations and hidden softmax layers which are essential features of transformer and mixture of experts architectures. With SAWY, our results provide design principles for the next generation of mixed-signal computing architectures with extreme efficiency.

\begin{preliminary}
\subsection{STASH}
\begin{itemize}
    \item we make a deterministic thing noisy and thus less reliable, why? Answer: we care a lot about always online-learning on-chip systems, where dropout is necessary for learning, anyway; we just also use it during inference and thus save area for nonlinearities by reusing the noise gen that we need anyway
    \item we have move the complexity from implementing a nonlinearity to implementing a inverse-transform-sampling noise generator, which might actually be WORSE; so why is this a good thing? 
    \begin{itemize}
        \item might be beneficial anyway, to improve training robustness (dropout, see also point above)
        \item Can use input-referred comparator noise (weak argument, because static, not well controllable)
        \item can be digital or analog or weird physics, can sit next to the circuit (open loop)
        \item can be dynamically changed to change nonlinearity
        \item needs fewer samples if low precision is fine
        \item could be computed in clever ways from counterpropagating bitstreams?
    \end{itemize}
    \item Jensen's inequality: convex nonlinearity (left half of softmax) will be systematically underestimated for a low number of samples; concave (right half) will be overestimated -> systematic distortion towards extremes. Hard to model numerically, that's why we have to show empirical results
    \item temporal averaging only has gains $\nicefrac{1}{\sqrt\nu}$, so $\Delta\Sigma$-noise shaping would be better
    \item spatial averaging would require scaling weights down as $\nicefrac{1}{N}$; this exacerbates vanishing gradient problem, adds additional parameters subject to drift $\to$ suboptimal solution; conclusion: rather than increased precision, network should use these degrees of freedom to increase expressivity
    \item we have not shown here how to build norms (but we showed softmax, where norm is limiting case of softmax for high temperature (?!)
    \item we have not shown attention, but softmax is crucial part; future work, Krotov citation
    \item we have used full gradients here, but theory applies likewise to backward pass
    \item we have only gone to 2000 neurons wide, 5 layers deep networks; would need to see for bigger networks
\end{itemize}

\end{preliminary}
\section{Methods}
\subsection{Estimating sigmoidal nonlinearities via sampling from latent preactivations through a noisy threshold}
Consider the $i^{\textrm{th}}$ neuron with its set of learnable weights $W_{ij}$ connecting it to the inputs $x_j$. It receives a current $\propto \tilde{y}_i = Wx$ from the crossbar as well as, possibly, a controlled noise current from a noise generator; it low-pass filters these currents into a preactivation voltage $y_i$, which is then passed through a comparator with threshold $\theta$ that adds its own input-referred noise.
For the analysis presented here, we assume that the combined additive noise $n_i \sim \mathcal{E}(\mu, \sigma)$ follows an exponential family distribution $\mathcal{E}(\cdot)$. We specifically consider logistic (parameters: $\{\mu=0, s\}$) and gaussian noise (parameters: $\{\mu=0, \sigma\}$). 

We then write the neuron's preactivation as
\begin{equation}
    y_i = \tilde{y}_i + n_i,
\end{equation}
i.e. a zero-mean noise distribution centered on its \emph{latent} (deterministic) preactivation.
%% write about generating samples!
The comparator draws independent bipolar samples $\{z^{(k)}_i\}$ by comparing $y_i$ to the fixed threshold $\theta$:
\begin{equation}
    z_i^{(k)} = \begin{cases}
        +1, & \textrm{if, } y_i > \theta, \\
        -1, & \textrm{if, } y_i \leq \theta
    \end{cases}
\end{equation}
We build the ternary activation by pairwise summing these samples ($\nu=2$); in general, for integration window $\nu$ we get
\begin{equation}
    \bar{\tau}_\nu = \frac1\nu \sum_{k = 1}^\nu z_i^{(k)} \quad \in \left\{-1, -\frac{\nu-2}{\nu}, \dots, 0, \dots, \frac{\nu-2}{\nu} +1\right\}
\end{equation}

\subsection{Computing expected state of the neurons for gaussian comparator noise}
Consider the neuron's noise follows a Gaussian distribution with probability density function (PDF) 
\begin{equation}
    \phi(x | \mu, \sigma) = \frac1\sigma \varphi\Big(\frac{x - \mu}{\sigma}\Big),\quad\text{where }\varphi(x) = \frac{1}{\sqrt{2\pi}} ~e^{-\frac{x^2}{2}}
\end{equation}
and thus cumulative distribution function (CDF) 
\begin{equation}
    \Phi\Big(\frac{x-\mu}{\sigma}\Big), \quad\text{where }\Phi(x) = \frac{1}{\sqrt{2}} \int_{-\infty}^x e^{\frac{-t^2}{2}} dt
\end{equation}

The expected output of the neuron is then
\begin{equation}
    \mathbb{E}_{\tilde{y}}[\bar{\tau}_2(\{z_i^{(k)}\})] = \sum_{a_i \in \{-1, 0, +1\}} a_i ~\mathrm{P}(\bar{\tau}_2(\{z_i^{(k)}\}) = a_i) \label{eq:exp_act_vrb}
\end{equation}

We perform a case-distinction, starting with $a_i = -1$. The corresponding probability is given as $\mathrm{P}(z_i^{(1)} \leq \theta ~\textrm{\&} ~ z_i^{(2)} \leq \theta)$. Since the additive noise is i.i.d., the probability can be written as the product of two events
\begin{align}
    \mathrm{P}(z_i^{(1)} \leq \theta ~\textrm{\&} ~ z_i^{(2)} \leq \theta) &= \mathrm{P}(z_i^{(1)} \leq \theta) ~ \mathrm{P}(z_i^{(2)} \leq \theta) \\
    &= \Bigg(1 - \Phi\Big(\frac{\tilde{y} - \theta}{\sigma}\Big)\Bigg)^2 \label{eq:phi_neg}
\end{align}

Similarly for the $a_i = +1$ case:
\begin{align}
    \mathrm{P}(z_i^{(1)} > \theta ~\& ~ z_i^{(2)} > \theta) &= \mathrm{P}(z_i^{(1)} > \theta) ~ \mathrm{P}(z_i^{(2)} > \theta) \\
    &= \Phi^2\Big(\frac{\tilde{y} - \theta}{\sigma}\Big) \label{eq:phi_pos}
\end{align}

Since the $a=0$ case cancels, combining Equations~\ref{eq:phi_neg}, \ref{eq:phi_pos} and Equation~\ref{eq:exp_act_vrb} yields the expected activation as

\begin{equation}
    \mathbb{E}_{\tilde{y}}[\bar{\tau}_2(\{z_i^{(k)}\})] = 2~\Phi\Big(\frac{\tilde{y} - \theta}{\sigma}\Big) - 1 \label{eq:exp_act}
\end{equation}

As indicated in Figure~\ref{fig:sigmoid_mc}c,d, this expected activation smoothly transitions between $-1$ and $+1$ and the activations map to the appropriate values depending on the distance between $\tilde{y}$ and threshold $\theta$. 

\subsection{Averaging over more samples to reduce the variance of the estimator}
Averaging more than two independent samples reduces variance further without biasing the estimator. In general: 
\begin{align}
    \mathbb{E[\bar{\tau}_\nu]} &= \frac1\nu \sum_k \mathbb{E}[z_i^{(k)}] = 2\Phi\Big(\frac{\tilde{y} - \theta}{\sigma}\Big) - 1\\
    \textrm{Var}[\bar{\tau}_\nu] &= \frac{1}{\nu^2} \sum_k \textrm{Var}[z_i^{(k)}] \\
    &= \frac4\nu \Phi\Big(\frac{\tilde{y} - \theta}{\sigma}\Big) \Bigg( 1- \Phi\Big(\frac{\tilde{y} - \theta}{\sigma}\Big)\Bigg),
\end{align}
where $\textrm{Var}[z_i^{(k)}]$ is the variance of a \emph{single} bipolar sample.

\subsection{Analytical estimator of gradient for gaussian noise}
The expected activation can be differentiated and the gradient can be used in the backward pass as
\begin{align}
    \dv{ }{\tilde{y}} \mathbb{E}_{\tilde{y}}[\tau_{\theta}(\{z_i^{(k)}\})] &= \dv{ }{\tilde{y}} \Bigg(2\Phi\Big(\frac{\tilde{y} - \theta}{\sigma}\Big) - 1\Bigg) = \frac2\sigma \varphi\Big(\frac{\tilde{y} - \theta}{\sigma}\Big) \label{eq:ex_g}
\end{align}

\subsection{Estimating gradient as a disagreement rate between consecutive samples}
The two-sample approach allows us to construct a sampling-based estimator for gradient. Let $g_i$ be the estimator that computes the \emph{disagreement} rate between the two samples. This can be readily implemented using a simple XOR logic in hardware. We get,
\begin{equation}
    g_i = \begin{cases}
        0, & \text{if  }~ \tau_{\theta}(\{z_i^{(k)}\}) \neq 0 \\
        1, & \text{if  }~ \tau_{\theta}(\{z_i^{(k)}\}) = 0
    \end{cases}
\end{equation}

The expected value of $g_i$ is thus
\begin{align}
    \mathbb{E}[g_i] &= 0\cdot \mathrm{P}(g_i = 0) + 1\cdot\mathrm{P}(g_i = 1) \\
    &= \mathrm{P}(z_i^{(1)} \leq \theta ~\& ~ z_i^{(2)} > \theta) + \mathrm{P}(z_i^{(1)} > \theta ~\& ~ z_i^{(2)} \leq \theta) \\
    &= 2\Phi\Big(\frac{\tilde{y} - \theta}{\sigma}\Big)\cdot \Bigg(1 - \Phi\Big(\frac{\tilde{y} - \theta}{\sigma}\Big)\Bigg) \label{eq:exp_g}
\end{align}

We note that, for logistic density, this estimator is unbiased gradient, as derived by Bengio et al. ~\cite{bengio2013estimating}. For gaussian density, comparing Eqs.~\ref{eq:ex_g}, \ref{eq:exp_g}, we note a bias. 
%We also note parallels between the heuristic boxcar approximation of gradient~\cite{neftci2019surrogate} and our approach. However, this disagreement rate echoes sensitivity of a neuron to the noise thus further establishing mathematical explainability of surrogate gradients.

\subsection{Designing efficient \texttt{softmax} estimators}
We can likewise derive an estimator for \texttt{softmax} layers using noisy winner-take-all samples. Consider exponential \texttt{softmax} layer $s_i$ given by
\begin{equation}
    s_i(\tilde{y}) = \frac{e^{\tilde{y}_i}}{\sum_{j=1}^{c} e^{\tilde{y}_j}}
\end{equation}
for $c$ neurons in the layer (corresponding to number of classes or tokens etc.). Given vector representation $\mathbf{s} = [s_1, s_2, \dots, s_c]$, its Jacobian $\mathbf{J}$ is
\begin{equation}
    \mathbf{J} = \textrm{diag}(\mathbf{s}) - \mathbf{s}\mathbf{s}^T
\end{equation}
Here, the diagonal elements indicate \emph{self-excitation} whereas off-diagonal elements indicate \emph{pairwise-inhibition}. 

In designing an estimator, we preserve two crucial aspects of softmax: (a) softmax layer must produce a probability distribution over the class labels, hence must integrate to 1, and (b) its Jacobian has a canonical form of \emph{self-excitation} (diagonal) and \emph{pairwise-inhibition} (off-diagonal). We consider that the vector of raw logits to softmax layer $\mathbf{\tilde{y}}$ is subject to neuron-wise i.i.d noise. We can hence draw winner-take-all (one-hot) samples from the distribution of preactivations as $\mathbf{h}^{(i)} \sim \mathbf{\tilde{y}}$. 
We define estimator $\mathbf{\hat{s}}_\nu$ over the integration window of $\nu$ samples as 
\begin{equation}
    \mathbf{\hat{s}}_\nu = \frac{1}{\nu}\sum_{i=1}^\nu \mathbf{h}^{(i)}
\end{equation}

Subsequently, we set the estimated Jacobian $\mathbf{J}_\nu$ as
\begin{equation}
    \mathbf{\hat{J}_\nu} = \underbrace{\textrm{diag}(\mathbf{\hat{s}}_\nu)}_{\textrm{self-excitation}} -  \underbrace{\mathbf{\hat{s}}_\nu \mathbf{\hat{s}}_\nu^T}_{\textrm{pairwise-inhibition}}
\end{equation}
This preserves the self-excitation, pairwise-inhibition structure of the exact Jacobian. 

Given that the samples are generated under a noisy threshold, the resulting softmax is a sigmoid-softmax, where the sigmoidal function corresponds to the CDF of the underlying noise distribution. Thus, for $f(x| \theta)$ as the CDF (for a Gaussian $\Phi(x| \mu, \sigma)$, and for logistic $\sigma(x| \mu, s) = \frac{1}{1 + e^{-\frac{(x - \mu)}{s}}}$, the sigmoid-softmax estimated using $\nu$ samples is
\begin{equation}
    \hat{s}_{i, \nu} = \frac{f(x_{i, \nu} | \theta_r)}{\sum_j f(x_{j, \nu} | \theta_r)}
\end{equation}
where $\theta_r$ is a reference parameter. In our simulations, for WTA, $\theta_r = \mu$ was chosen to be the largest preactivation $\tilde{y}_{\textrm{max}}$. Choosing an arbitrary reference can be used to obtain a \emph{top-k} winner estimator. In Figure~\ref{fig:softmax_estimator}, we show comparison between $\hat{s}_{i, \nu}$ and $\hat{s}_i$ which is the full-precision sigmoid-softmax function.

\subsection{$\Delta\Sigma$ sampling for first order noise shaping}
In order to achieve first-order noise shaping, we designed neurons with $\Delta\Sigma$ sampler. Let the preactivation along $i^{th}$ column of the crossbar be $\tilde{y}_i$ (see Figure~\ref{fig:illustrative_fig}c). Samples $y_i[k]$ drawn from $\tilde{y}_i$ are accumulated in the hidden state $h_i[k]$. We consider ``leaky" hidden state with leak factor $\lambda$, where $\lambda = 0$ corresponds to no leak. The quantizer $Q$ is subject to noise $n_i[k]$ and generates bipolar samples $z_i[k]$. The outputs $z_i[k]$ are fed back to close the loop without decimation. 

The $\Delta\Sigma$ sampler can be described as
\begin{align}
    h_i[k + 1] &= (1 - \lambda)h_i[k] + \underbrace{\tilde{y_i} - z_i[k]}_{y_i[k]} \label{eq:hidden-state-ds} \\
    z_i[k] &= Q(h_i[k] + n_i[k]), \quad z_i[k] \in \{-1, +1\}
\end{align}
Averaging Eq.~\ref{eq:hidden-state-ds} across the integration window $\nu$, we get,
\begin{equation}\label{eq:delta-sigma-noise-shaping}
    \bar{z}_i = \tilde{y}_i - \underbrace{\frac{h_i[\nu] - h_i[0]}{\nu}}_{\sim~\mathcal{O}(1/\nu)} - \underbrace{\lambda \frac1\nu \sum_{j = 0}^{\nu-1} h_i[j]}_{\sim~\mathcal{O}(\lambda/\sqrt{\nu})}
\end{equation}

Thus, in addition to first-order noise shaping, we note that the effect of leak fluctuations is small for $\lambda \ll \sqrt{\nu}$.

We compute the effective number of bits (ENOB) for $\Delta\Sigma$ and Bernoulli samplers using the equation~\cite{ieee2020ieee}
\begin{equation}
    \mathrm{ENOB} = \mathrm{log}_2 \Bigg(\frac{\mathrm{FSR}}{\sqrt{12}\epsilon_{\mathrm{RMS}}}\Bigg)
\end{equation}
where FSR is full-scale range and $\epsilon_{\mathrm{RMS}}$ is the RMS error between sampler output and the reference signal.

%% HOUSEKEEPING
\section{Authorship}
VJ, JL and GC developed the conceptual framework. VJ ran simulations and prepared the results. All authors wrote and edited the manuscript. 
\section{Data Availability}
We exclusively use publicly available and validated synthetic datasets. The code to generate data for the manuscript are openly accessible at https://github.com/vjaltare/sawy

\section{Code Availability}
Code used to generate figures for this manuscript can be accessed openly at https://github.com/vjaltare/sawy
\section{Acknowledgements}
We are thankful for insightful discussions with Jiahao Song, Leif Gibb, Jeonghoon Kim, Rommani Mondal and other members from the Institute for Neural Computation. We thank Robert Buffington for IT support.
\section{Funding Declarations}
This study has been supported by Office of Naval Research.
\section{Competing Interests}
The University of California has filed a provisional patent with all authors as inventors. Future correspondence about commercialization can be sent to oic-commercialize@ucsd.edu

%% REFERENCES
\printbibliography

\end{document}